%% file: main.tex
\documentclass[10pt,twocolumn,letterpaper]{article}

\usepackage{cvpr}      

\usepackage{multirow}
\usepackage{stfloats}
\usepackage{colortbl} 

\input{preamble}
\definecolor{cvprblue}{rgb}{0.21,0.49,0.74}
\usepackage[pagebackref,breaklinks,colorlinks,allcolors=cvprblue]{hyperref}

\AtBeginDocument{
\crefname{figure}{Fig.}{Figs.}
\crefname{table}{Tab.}{Tabs.}
\crefname{section}{Sec.}{Secs.}
\crefname{subsection}{Sec.}{Secs.}
\crefname{equation}{Eq.}{Eqs.}
\crefname{appendix}{Appendix}{Appendices}
}

\def\confName{CVPR}
\def\confYear{2027}

\title{From Visual Priors to Actions: Vision-First Language-Conditioned Manipulation}

\newcommand{\affnum}[1]{\textsuperscript{\textcolor{cvprblue}{#1}}}
\newcommand{\authorname}[2]{\textbf{#1}\affnum{#2}}
\author{%
  \authorname{Zijian Song}{1,*} \qquad
  \authorname{Jinyang Xiao}{1,*} \qquad
  \authorname{Dianmo Sheng}{3} \qquad
  \authorname{Jiaze Li}{3} \\[2pt]
  \authorname{Zhenlong Yuan}{5} \qquad
  \authorname{Liang Lin}{1,2,4} \qquad
  \authorname{Guangrun Wang}{1,2,4,\textdagger} \\[6pt]
  {\normalsize
    \affnum{1}\,Sun Yat-sen University \qquad
    \affnum{2}\,X-Era AI Lab \qquad
    \affnum{3}\,Kuaishou} \\[-1pt]
  {\normalsize \affnum{4}\,Guangdong Key Laboratory of Big Data Analysis and Processing} \\[-1pt]
  {\normalsize \affnum{5}\,Institute of Computing Technology, Chinese Academy of Sciences} \\[3pt]
  {\small\itshape \affnum{*}\,Equal contribution \qquad
    \affnum{\textdagger}\,Corresponding author}%
}

\begin{document}
\iftoggle{cvprfinal}{\maketitle}{%
  \toggletrue{cvprfinal}\maketitle\togglefalse{cvprfinal}%
}
\begin{figure*}[!b]
    \centering
    \includegraphics[width=0.8\linewidth]{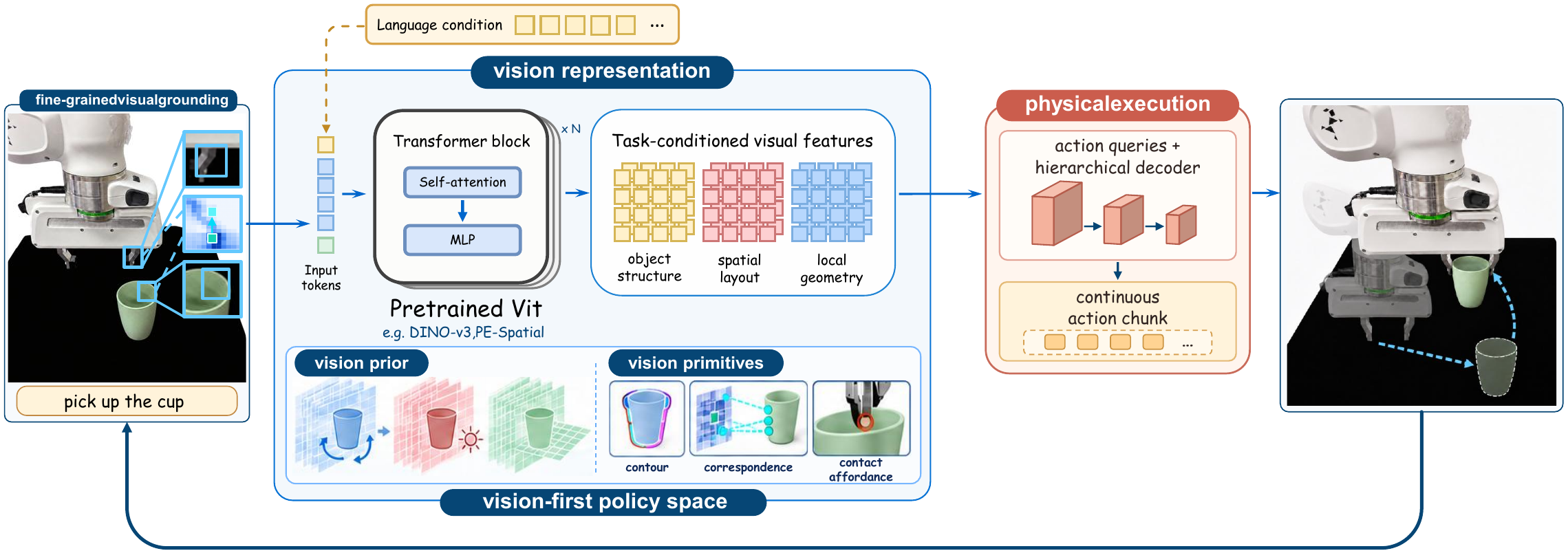}
    \vspace{-0.2cm}
    \caption{Visual representations carry manipulation. The loop emphasizes the computational path studied in this paper: visual representations connect fine-grained grounding to robot actions, while language specifies the task objective and selects the relevant evidence.}
    \label{fig:figure1}
\end{figure*}
\input{section/0-abstract}
\input{section/1-intro}
\input{section/2-relatedwork}
\input{section/4-method}
\input{section/5-experiment}
\input{section/6-conclusion}



{
    \small
    \bibliographystyle{ieeenat_fullname}
    \bibliography{main}
}




\end{document}

%% file: section/0-abstract.tex
\begin{abstract}
Vision-Language-Action (VLA) models connect language instructions, visual observations, and robot actions, yet reliable manipulation still depends on representations that preserve fine-grained object structure and spatial relations. We study a vision-first language-conditioned policy in which pretrained Vision Transformers (ViTs) serve as the principal policy workspace, while language provides task-level conditioning. We instantiate this design with DINO-v3 and PE-Spatial, which provide dense correspondence and spatially structured visual features, respectively. A standard Mixture-of-Transformers mechanism lets the two visual backbones exchange information across depth, and a hierarchical action readout converts their visual representations into continuous action chunks. Without large-scale robot-action or embodied pretraining, our policy reaches 96.95\% average success on LIBERO and 68.3\% aggregate success on the complete LIBERO-Plus benchmark. On the first 12 RoboTwin tasks under single-task training, it reaches 69.25\% clean and 26.75\% randomized success. On a Franka real-robot platform, it achieves 73.64\% average success across five tasks and tested out-of-distribution scene variations, exceeding both baselines fine-tuned on the same demonstrations. These results support pretrained visual representations as a strong policy workspace for language-conditioned physical manipulation, while the remaining gap under language perturbations and broader multi-task evaluation identifies the next evidence needed for a complete robustness claim.
\end{abstract}

%% file: section/1-intro.tex
\renewcommand{\floatpagefraction}{0.8}

\vspace{-0.2cm}
\section{Introduction}


A robot that follows a language instruction must locate contact regions, preserve task-defining spatial relations, and produce stable continuous actions, which becomes especially difficult when appearance, layout, objects, or viewpoints change.

Vision-Language-Action (VLA) models connect observations and instructions to robot actions~\cite{zitkovich2023rt,kim2024openvla,bjorck2025gr00t,zhan2026stable}. RT-2 and OpenVLA transfer semantic knowledge through language-centered or multimodal backbones, while action-pretraining methods such as $\pi_{0.5}$ strengthen action generation~\cite{zitkovich2023rt,kim2024openvla,pi05vision}. This progress leaves a policy-design question: for fine-grained manipulation, should the intermediate workspace be language-centered, or can a pretrained visual representation carry more computation from observation to action?

Modern visual foundation models already encode information that manipulation needs: dense features preserve local correspondence and object structure, while spatially trained features organize layout and semantic parts; yet many VLA systems use them mainly as perception front ends or conditioning for a language-centered policy, leaving their role as the principal action workspace untested.

We address this question with a \emph{vision-first language-conditioned policy}: as illustrated in~\cref{fig:figure1}, pretrained Vision Transformers (ViTs) represent the images, language is projected into their space, learnable action queries read task-relevant evidence, and a hierarchical action head maps depth-wise representations to continuous action chunks. Visual tokens form the policy workspace, while language selects task-conditioned evidence.

We instantiate the policy with DINO-v3~\cite{2025dinov3} for dense correspondence and PE-Spatial~\cite{bolya2026perception} for spatially organized features, exchange their streams through standard Mixture-of-Transformers (MoT) layers~\cite{liang2024mixture}, and connect depth-wise representations to the action head through hierarchical readout; Sec.~\ref{sec:method} gives the details.

Across the first 12 RoboTwin tasks, the single-task policy reaches 69.25\% clean and 26.75\% randomized success without action or embodied pretraining; it reaches 96.95\% on LIBERO and 68.3\% on LIBERO-Plus, leading the listed baselines under camera, lighting, background, and layout shifts, and reaches 73.64\% on five Franka tasks under layout, distractor, and lighting changes, exceeding both matched fine-tuned baselines. The evaluated scopes are detailed in Sec.~\ref{sec:experiments}.

This paper makes three contributions:
\begin{itemize}
    \item \textbf{Vision-first policy.} We formulate a language-conditioned manipulation policy in which pretrained visual representations serve as the principal policy workspace, while language provides task-level conditioning.
    \item \textbf{Visual representation to action.} We instantiate the design with DINO-v3 and PE-Spatial, project language and action queries into the visual space, and use a standard Mixture-of-Transformers mechanism with hierarchical action readout to produce continuous action chunks.
    \item \textbf{Cross-benchmark and real-robot evidence.} We evaluate the design on RoboTwin, LIBERO, LIBERO-Plus, and a Franka platform, and use controlled backbone and initialization ablations to identify which parts of the visual policy workspace support physical execution.
\end{itemize}

%% file: section/2-relatedwork.tex
\section{Related Work}

\subsection{Vision-Language-Action Models}

Vision-Language-Action (VLA) models connect observations, instructions, and actions through a shared pretrained policy. RT-2 transfers web-scale vision-language knowledge to control~\cite{zitkovich2023rt}, while OpenVLA adapts an open vision-language backbone to robot learning~\cite{kim2024openvla}. Generalist datasets and policies extend this formulation across tasks and embodiments~\cite{o2024open,team2024octo,bjorck2025gr00t,team2025gemini}. Action-centric variants add flow matching, action tokenization, or latent action representations~\cite{black2024pi_0,pi05vision,pertsch2025fast,bu2025univla,zheng2025x}, while reasoning and feedback support driving and contact-rich control~\cite{yuan2025autodrive,wang2026gpt}.
These methods organize language, vision, and action in a shared multimodal space. Spatial and temporal prompts refine this space, while World Action Models couple predicted visual dynamics with executable actions~\cite{li2026causal,ye2026world,yuan2026fast,ye2026gigaworld,song2025physical}. We instead ask whether a pretrained visual representation can be the principal workspace, with language as task-level conditioning.

\subsection{Visual Representation in VLAs}

A recent line makes visual or latent representations more useful for action prediction. TraceVLA adds visual trace prompting~\cite{zheng2024tracevla}, BridgeVLA studies input-output alignment for 3D manipulation~\cite{li2026bridgevla}, and SpatialVLA incorporates spatial representations into a VLA policy~\cite{qu2025spatialvla}. These methods share our premise that visual structure should influence control beyond a passive encoder, but retain a unified language or multimodal policy interface.
Vision-geometry backbones and geometric action models move closer to visual policy substrates~\cite{song2026robotic,han2026geometric,team2026e0}. They show the value of geometric evidence, but do not study our combination of DINO-v3 and PE-Spatial tokens, projected language, and hierarchical action queries for continuous chunks.
Our policy takes this direction to the policy-space level. DINO-v3 and PE-Spatial are adapted directly as backbones, interact through standard MoT layers, and receive language as task-level conditioning. Vision is therefore the principal space in which observations are organized and converted into actions.

\subsection{Pretrained ViTs for Robotic Learning}

Vision Transformers provide general-purpose representations through scaling and self-supervised or predictive pretraining. ViT established the scalable image transformer~\cite{dosovitskiy2020image}; DINO, MAE, I-JEPA, and DINOv2 preserve transferable structure, dense correspondence, and local geometry~\cite{caron2021emerging,he2022masked,assran2023self,oquab2024dinov2,el2024scalable}. SAM, EVA, SigLIP, and Perception Encoder extend these representations to segmentation, grounding, and aligned perception~\cite{kirillov2023segment,fang2024eva,zhai2023sigmoid,bolya2026perception,ravi2025sam}. Grounded visual evidence also supports action and interaction recognition~\cite{yuan2025video,yuan2026if}.
In robotic learning, these encoders often serve as perception modules inside language-centric policies. We treat them as the main computational space: DINO-v3 and PE-Spatial interact through MoT~\cite{liang2024mixture} before hierarchical action readout.

%% file: section/4-method.tex
\section{Method}
\label{sec:method}

\subsection{Overview}

We study language-conditioned robotic manipulation from visual observations. Each demonstration contains observations, robot states, and actions paired with an instruction. At step $t$, the policy receives multi-view images $O_t=\{I_t^{(v)}\}_{v=1}^{V}$, instruction $l$, and state $s_t$. The target action chunk is
$$
A_t
=
\left[
a_t,a_{t+1},\ldots,a_{t+K-1}
\right]
\in \mathbb{R}^{K\times d_a},
$$
where $K$ is the chunk length and $d_a$ the action dimension. The policy predicts the future sequence from the current input:
$$
\hat{A}_t
=
\pi_\theta(O_t,s_t,l)
=
\left[
\hat{a}_{t|t},
\hat{a}_{t+1|t},
\ldots,
\hat{a}_{t+K-1|t}
\right],
$$
where $\hat{a}_{t+k|t}$ is the prediction for step $t+k$.

\begin{figure*}[t]
    \centering
    \includegraphics[width=0.9\linewidth]{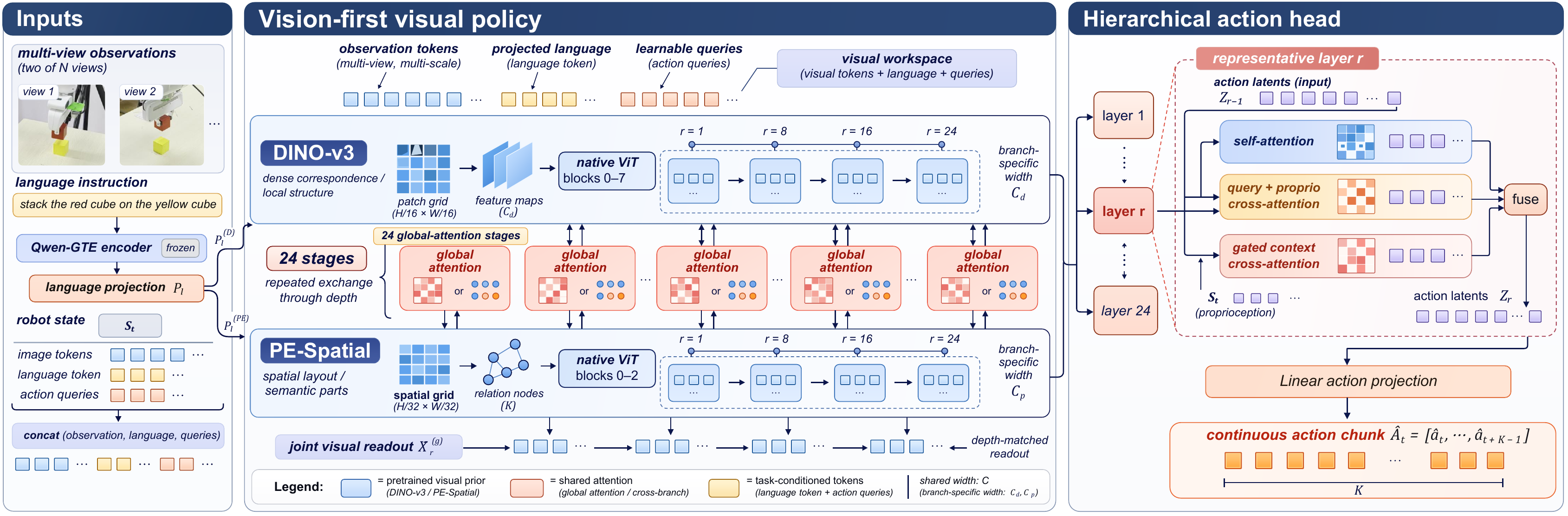}
    \caption{Task-conditioned visual representations are converted into continuous actions. Multi-view observations, a projected language token, and learnable queries enter native DINO-v3 and PE-Spatial streams, which exchange representations at 24 global-attention stages. A hierarchical action head reads each joint representation with self-attention, query-and-proprioception cross-attention, and gated context cross-attention before linear action projection.}
    \label{fig:method_overview}
\end{figure*}

Figure~\ref{fig:method_overview} summarizes the signal path: input tokens are processed by the two vision streams, exchanged at 24 global-attention stages, and mapped by three action-head attention paths to a continuous chunk. Visual tokens define the workspace; proprioception enters only in the action head.

\subsection{Vision Backbones for Policy Learning}

\subsubsection{DINO-v3 and PE-Spatial}

We use DINO-v3~\cite{2025dinov3} and PE-Spatial~\cite{bolya2026perception} as complementary visual backbones: DINO-v3 provides dense local correspondence, while PE-Spatial emphasizes spatially organized features. We evaluate each alone and their MoT combination.

We preserve each model's native image tokenization. DINO-v3 applies its original PatchEmbed stem to each view and flattens the feature grid into observation tokens:
$$
X_{t,\mathrm{obs}}^{(\mathrm{D})}
=
\mathop{\Vert}_{v=1}^{V}
\operatorname{Flatten}_{hw}
\!\left(
\operatorname{PatchEmbed}_{\mathrm{D}}
\!\left(I_t^{(v)}\right)
\right).
$$
PE-Spatial uses its original strided convolutional patch projection with kernel and stride equal to patch size $p_{\mathrm{PE}}$. We flatten the grid, add its checkpoint-specific absolute positional embedding when enabled, and normalize before Transformer processing:
$$
\begin{aligned}
X_{t,\mathrm{obs}}^{(\mathrm{PE})}
&=
\mathop{\Vert}_{v=1}^{V}
\operatorname{LN}_{\mathrm{pre}}
\!\Bigl(
\operatorname{Flatten}_{hw}
\!\left(
\operatorname{Conv}^{\mathrm{PE}}_{p_{\mathrm{PE}}\times p_{\mathrm{PE}},\,s=p_{\mathrm{PE}}}
\!\left(I_t^{(v)}\right)\right)
\\[-2pt]&\qquad + P_{\mathrm{abs}}^{\mathrm{PE}}(h_v,w_v)
\Bigr).
\end{aligned}
$$
Both backbones retain their native rotary positional encodings.

We append language and action-query tokens to each pretrained ViT. After mapping all groups to width $d_m$,
$$
X_{t,0}^{(m)}
=
\left[
X_{t,\mathrm{obs}}^{(m)}
\;\Vert\;
X_{\mathrm{lang}}^{(m)}
\;\Vert\;
X_{\mathrm{qry}}^{(m)}
\right]
\in
\mathbb{R}^{(N_O+N_l+N_A)\times d_m},
$$
where $N_O$, $N_l$, and $N_A$ are the observation, language, and query token counts, and $\Vert$ denotes concatenation. Their action-head interface is given below.

All token types pass through the pretrained blocks. For backbone $m$ with $L_m$ layers, let $X_{t,k}^{(m)}$ and $\bar{X}_{t,k}^{(m)}$ denote block $k$'s input and output:
$$
\bar{X}_{t,k}^{(m)}
=
\operatorname{TransformerBlock}_{k}^{(m)}
\!\left(X_{t,k}^{(m)}\right),
\quad k=0,\ldots,L_m-1.
$$
For an individual backbone, or a depth without global interaction,
$$
X_{t,k+1}^{(m)}=\bar{X}_{t,k}^{(m)}.
$$
The action head reads these depth-wise representations through matched interfaces.

\subsubsection{Mixture of Vision Transformers}

We combine DINO-v3 and PE-Spatial with standard Mixture-of-Transformers (MoT) layers~\cite{liang2024mixture}. Each branch updates tokens in its native space, then a global-attention stage exchanges information across branches to produce joint readouts.

We use 24 global-attention stages. Let $L_{\mathrm{D}}=32$ and $L_{\mathrm{PE}}=50$ be the depths, with zero-based block indices. DINO-v3 blocks $0$--$7$ and PE-Spatial blocks $0$--$2$ first build branch-specific representations; at stage $r\in\{1,\ldots,24\}$, paired indices are
$$
k_{\mathrm{D}}(r)=r+7,
\qquad
k_{\mathrm{PE}}(r)=2r+1.
$$
Thus DINO-v3 blocks $8$--$31$ pair with PE-Spatial blocks $3,5,\ldots,49$, with the intervening even-indexed PE-Spatial block applied between stages.

Because the branches have widths $d_{\mathrm{D}}$ and $d_{\mathrm{PE}}$, branch-specific query, key, and value projections map both outputs to shared width $d_g$ before concatenation:
$$
\begin{aligned}
Q_{t,r} &=
\left[
\bar{X}_{t,k_{\mathrm{D}}(r)}^{(\mathrm{D})}W_{Q,r}^{(\mathrm{D})}
\;\Vert\;
\bar{X}_{t,k_{\mathrm{PE}}(r)}^{(\mathrm{PE})}W_{Q,r}^{(\mathrm{PE})}
\right],\\
K_{t,r} &=
\left[
\bar{X}_{t,k_{\mathrm{D}}(r)}^{(\mathrm{D})}W_{K,r}^{(\mathrm{D})}
\;\Vert\;
\bar{X}_{t,k_{\mathrm{PE}}(r)}^{(\mathrm{PE})}W_{K,r}^{(\mathrm{PE})}
\right],\\
V_{t,r} &=
\left[
\bar{X}_{t,k_{\mathrm{D}}(r)}^{(\mathrm{D})}W_{V,r}^{(\mathrm{D})}
\;\Vert\;
\bar{X}_{t,k_{\mathrm{PE}}(r)}^{(\mathrm{PE})}W_{V,r}^{(\mathrm{PE})}
\right].
\end{aligned}
$$
Here, $W_{Q,r}^{(m)},W_{K,r}^{(m)},W_{V,r}^{(m)}\in\mathbb{R}^{d_m\times d_g}$ align branch $m$ with the common space. Joint attention gives
$$
\begin{aligned}
\bar{X}_{t,r}^{(g)}
&=
\operatorname{GlobalAttention}_{r}
\!\left(
\bar{X}_{t,k_{\mathrm{D}}(r)}^{(\mathrm{D})},
\bar{X}_{t,k_{\mathrm{PE}}(r)}^{(\mathrm{PE})}
\right)\\
&=
\operatorname{Attention}_{r}
\!\left(Q_{t,r},K_{t,r},V_{t,r}\right)
\in
\mathbb{R}^{2(N_O+N_l+N_A)\times d_g}.
\end{aligned}
$$
The superscript $g$ denotes the shared space. Before splitting, $\bar{X}_{t,r}^{(g)}$ also feeds action-head layer $r$ (Fig.~\ref{fig:method_overview}). The DINO-v3 recurrence is
$$
X_{t,k+1}^{(\mathrm{D})}
=
\begin{cases}
\bar{X}_{t,k}^{(\mathrm{D})},
& k\neq k_{\mathrm{D}}(r),\\[4pt]
\left[\bar{X}_{t,r}^{(g)}\right]_{\mathrm{D}}
W_{O,r}^{(\mathrm{D})},
& k=k_{\mathrm{D}}(r),\quad r=1,\ldots,24.
\end{cases}
$$
For PE-Spatial, the first three and subsequent even-indexed outputs pass to the next native block; odd-indexed outputs from block $3$ onward enter global attention:
$$
X_{t,k+1}^{(\mathrm{PE})}
=
\begin{cases}
\bar{X}_{t,k}^{(\mathrm{PE})},
& k\neq k_{\mathrm{PE}}(r),\\[4pt]
\left[\bar{X}_{t,r}^{(g)}\right]_{\mathrm{PE}}
W_{O,r}^{(\mathrm{PE})},
& k=k_{\mathrm{PE}}(r),\quad r=1,\ldots,24.
\end{cases}
$$
Here, $[\cdot]_m$ selects branch-$m$ positions and $W_{O,r}^{(m)}\in\mathbb{R}^{d_g\times d_m}$ restores native width. Standard normalization and residual operations are omitted; alignment occurs only in global attention.

Individual policies expose DINO-v3 blocks $8$--$31$ or PE-Spatial blocks $3,5,\ldots,49$; MoT exposes $\bar{X}_{t,r}^{(g)}$ at each stage, aligning all 24 visual readouts with action-head updates.

\subsection{Language Conditioning in the Policy Space}

Language specifies the task while vision defines the workspace. A frozen Qwen-GTE encoder produces a pooled instruction representation, and a trainable projection maps it to backbone $m$'s space:
$$
X_{\mathrm{lang}}^{(m)}
=
P_l^{(m)}\!\left(\operatorname{QwenGTE}(l)\right)
\in \mathbb{R}^{N_l\times d_m}.
$$
Branch-specific projection supports DINO-v3, PE-Spatial, and MoT without modifying the language encoder. Concatenated with observations and queries, the token specifies behavior, target, and relation; visual tokens provide execution evidence.

\subsection{Hierarchical Action Readout}

We convert contextualized visual representations into controls with learnable action queries and a Transformer regression head. Each branch appends $N_A$ query tokens $X_{\mathrm{qry}}^{(m)}\in\mathbb{R}^{N_A\times d_m}$ that gather action-relevant information.

Let $\bar{X}_{t,r}$ denote the $r$-th action-head readout: the native output of block $k_{\mathrm{D}}(r)$ or $k_{\mathrm{PE}}(r)$ for an individual backbone, and the joint sequence $\bar{X}_{t,r}^{(g)}$ before splitting for MoT. Its query slice is $\bar{X}_{t,r,\mathrm{qry}}$; observation and language slices are grouped as
$$
\bar{X}_{t,r,\mathrm{ctx}}
=
\left[
\bar{X}_{t,r,\mathrm{obs}}
\;\Vert\;
\bar{X}_{t,r,\mathrm{lang}}
\right].
$$
For MoT, slices include positions from both branches; otherwise, they come from the individual branch.

A 24-layer Transformer head maps these features to actions. Self-attention models action-latent dependencies, query-and-proprioception cross-attention retrieves control evidence, and gated context cross-attention accesses the visual-language sequence. Starting from $Z_{t,0}=Z_0\in\mathbb{R}^{K\times d_z}$, layer $r$ fuses
$$
\begin{aligned}
\widetilde{Z}_{t,r}
={}&
\Bigl[
\operatorname{SelfAttn}_r\!\left(Z_{t,r-1}\right)
\;\Vert\\
&
\operatorname{CrossAttn}_r^{\mathrm{qry}}\!\left(
Z_{t,r-1},
\left[\bar{X}_{t,r,\mathrm{qry}}\Vert P_s(s_t)\right]
\right)
\;\Vert\\
&
\tanh(\gamma_r)
\operatorname{CrossAttn}_r^{\mathrm{ctx}}\!\left(
Z_{t,r-1},\bar{X}_{t,r,\mathrm{ctx}}
\right)
\Bigr]
W_{\mathrm{fuse},r},\\
&
r=1,\ldots,24.
\end{aligned}
$$
Here, $P_s$ projects proprioception, $\tanh(\gamma_r)$ gates context, and $W_{\mathrm{fuse},r}\in\mathbb{R}^{3d_z\times d_z}$ restores head width. Standard Transformer operations are omitted. Pairing each layer with its readout exposes the feature hierarchy; robot state enters only through the action head.

After the 24 updates, the continuous action chunk is
$$
\hat{A}_t
=
\operatorname{Linear}_{\mathrm{act}}\!\left(Z_{t,24}\right)
\in\mathbb{R}^{K\times d_a}.
$$
The model regresses all $K$ controls in parallel.

\subsection{Optimization and Training Setup}

We optimize mean $\ell_1$ action loss, $\mathcal{L}_{\mathrm{action}}=(K d_a)^{-1}\|\hat{A}_t-A_t\|_1$. The pooled language representation gives $N_l=1$ and $N_A=K$. We adapt visual backbones with LoRA, train task-specific modules, and evaluate an exponential moving average (EMA) of the approximately 500M-parameter policy.

The policies receive no large-scale action or embodied pretraining, including Open X-Embodiment (OXE), and train directly on each downstream task's demonstrations. LoRA settings and hyperparameters are in the appendix.

%% file: section/5-experiment.tex
\section{Experiments}
\label{sec:experiments}

We evaluate the vision-first policy in the order defined by our claim map. We first measure task performance and clean-to-random transfer on RoboTwin 2.0, then compare the policy with published LIBERO baselines and isolate the contributions of the visual backbones, language projection, and checkpoint initialization. We next evaluate zero-shot robustness on LIBERO-Plus and finish with real-robot experiments under out-of-distribution scene changes. The experiments use success rate as the primary metric; all percentages in the tables are task success rates.

\subsection{Experimental Setup}

\paragraph{Benchmarks and protocols.}
RoboTwin 2.0 provides bimanual tabletop manipulation tasks with clean and domain-randomized evaluation conditions~\cite{chen2025robotwin}. We train one policy per task from clean demonstrations and evaluate the first 12 benchmark tasks under the official clean and randomized settings. This subset covers object adjustment, ranking, button interaction, handover, grasping, dumping, and lifting, and gives a focused per-task diagnostic under the single-task protocol. Each task uses the standard 50 clean demonstrations and 100 evaluation trials in each condition. We do not interpret this 12-task study as a full 50-task leaderboard result. Instead, it measures whether a policy without action or embodied pretraining can transfer from clean demonstrations to randomized scenes when task identity is held fixed. Single-task evaluation is also used by recent RoboTwin studies such as Grounded Action Model~\cite{zhang2026grounded}.

LIBERO contains four standard 10-task suites: LIBERO-Spatial, LIBERO-Object, LIBERO-Goal, and LIBERO-Long~\cite{liu2023libero}. We train a separate checkpoint for each suite using the released 50 demonstrations per task and evaluate 50 trials per task. LIBERO-Plus extends the benchmark with 10,030 generated instances and seven perturbation dimensions~\cite{fei2025libero}. We directly evaluate the LIBERO-trained MoT checkpoint on all LIBERO-Plus instances without tuning on the new benchmark, and report both the seven dimension-wise rates and the aggregate score. The dimension-wise values below follow the final values in the experiment summary.

\paragraph{Baselines.}
The LIBERO comparison includes autoregressive, diffusion, flow-matching, spatial, and world-action policies. All LIBERO and LIBERO-Plus rows use the benchmark's standard two-view input protocol. In addition to the commonly reported VLA baselines, we include published or reliably reproduced Diffusion Policy, DiT Policy, and MDT references. For RoboTwin, Table~\ref{tab:robotwin12} extracts the first 12 per-task entries from the official RoboTwin 2.0 leaderboard~\cite{chen2025robotwin}; the source board uses 50 tasks, 100 trials per task, and explicitly labels co-trained and single-task runs. We recompute the displayed averages over exactly these 12 tasks. The table uses a superscript $^{*}$ to mark co-trained runs; rows without the mark are single-task. The $\pi_{0.5}$ single-task reference is included as a published/reproduced reference, for which a randomized score is not available.

\paragraph{Training and evaluation.}
Our policy uses DINO-v3 and PE-Spatial visual pretraining but no large-scale robot-action or embodied pretraining. On LIBERO and RoboTwin, we train with the same downstream demonstrations used by the corresponding protocol. For the real-robot study, the five tasks use 50, 79, 60, 50, and 21 demonstrations, respectively, and each condition is evaluated over 20 trials. OpenVLA and $\pi_{0.5}$ are fine-tuned on the same task-specific real-robot demonstrations for comparison. We report aggregate scores only when the underlying task-level trials are available; dimension-wise LIBERO-Plus scores are not averaged arithmetically because the official Total score is instance-weighted.

\subsection{RoboTwin Main Results}

\paragraph{Clean-to-random transfer.}
Table~\ref{tab:robotwin12} reports the first 12 RoboTwin tasks. A superscript $^{*}$ denotes co-training, while unmarked rows are single-task; the final column reports the arithmetic mean of the clean and random averages. Within the no-pretraining group, our policy achieves the highest combined mean (48.00\%) and randomized average (26.75\%), while FastWAM has the highest clean average (80.92\%). Our policy reaches 69.25\% in clean scenes and 26.75\% under randomization. It exceeds the single-task $\pi_0$ reference by 12.33 points in clean scenes and 5.00 points under randomization. It also exceeds the reported single-task $\pi_{0.5}$ clean reference by 8.92 points. The mixed-task $\pi_{0.5}$ run remains stronger under randomization, so the table separates task-specific fitting from cross-task co-training rather than claiming a full-board ranking.

The per-task pattern shows where the single-task policy is effective. Ours reaches 100\% clean success on Adjust Bottle and Handover Mic, and it improves over $\pi_0$ on Click Alarmclock, Click Bell, Handover Block, Hanging Mug, and Lift Pot. Randomized evaluation remains difficult for all policies, but our method retains higher success than $\pi_0$ on Adjust Bottle, Click Alarmclock, Dump Bin Bigbin, and Lift Pot. These results support a scoped claim: visual foundation representations can deliver the strongest aggregate performance among the listed no-pretraining methods while multi-task robustness remains an open direction.

\begin{table*}[t]
\centering
\caption{RoboTwin 2.0 clean/randomized success rates on the first 12 benchmark tasks. Each task cell reports clean/random (\%), and the penultimate column reports the corresponding clean/random averages over the 12 tasks. The final column is $(\mathrm{clean}+\mathrm{random})/2$. Leaderboard baselines are copied from the official 50-task board and retain the published setting; all displayed averages are recomputed over these 12 tasks. A superscript $^{*}$ after a method denotes co-training; methods without $^{*}$ are single-task. The Pretrain column records large-scale robot-action or embodied pretraining: ``Yes'' denotes known pretraining and ``No'' denotes no such pretraining. Ours uses single-task training and no action or embodied pretraining. The $\pi_{0.5}$ single-task reference has no reported randomized score. Bold values identify the best result within the no-pretraining group only.}
\label{tab:robotwin12}
\scriptsize
\resizebox{\textwidth}{!}{%
\begin{tabular}{llcccccccccccccc}
\hline
Method & Pretrain & \shortstack{Adjust\\Bottle} & \shortstack{Beat Block\\Hammer} & \shortstack{Blocks\\Ranking RGB} & \shortstack{Blocks\\Ranking Size} & \shortstack{Click\\Alarmclock} & \shortstack{Click\\Bell} & \shortstack{Dump Bin\\Bigbin} & \shortstack{Grab\\Roller} & \shortstack{Handover\\Block} & \shortstack{Handover\\Mic} & \shortstack{Hanging\\Mug} & \shortstack{Lift\\Pot} & \shortstack{Clean/Random\\Avg.} & \shortstack{Mean\\$(C+R)/2$} \\
\hline
RDT~\citeyearpar{liu2025rdt} & Yes & 81/75 & 77/37 & 3/0 & 0/0 & 61/12 & 80/9 & 64/32 & 74/43 & 45/14 & 90/31 & 23/16 & 72/9 & 55.83/23.17 & 39.50 \\
$\pi_0$~\citeyearpar{black2024pi_0} & Yes & 90/56 & 43/21 & 19/5 & 7/1 & 63/11 & 44/3 & 83/24 & 96/80 & 45/8 & 98/13 & 11/3 & 84/36 & 56.92/21.75 & 39.33 \\
starVLA~\citeyearpar{ye2026starvla}$^{*}$ & Yes & 84/0 & 75/2 & 39/2 & 14/0 & 60/0 & 75/7 & 54/4 & 94/44 & 6/0 & 66/1 & 1/0 & 68/0 & 53.00/5.00 & 29.00 \\
Abot-M0~\citeyearpar{yang2026abot}$^{*}$ & Yes & 99/49 & 72/33 & 61/23 & 33/7 & 0/21 & 5/11 & 89/68 & 100/91 & 16/0 & 90/22 & 7/4 & 51/29 & 51.92/29.83 & 40.88 \\
GalaxeaVLA~\citeyearpar{jiang2509galaxea}$^{*}$ & Yes & 100/10 & 82/31 & 42/1 & 19/0 & 79/7 & 77/27 & 88/40 & 100/33 & 10/0 & 85/2 & 20/1 & 75/0 & 64.75/12.67 & 38.71 \\
EventVLA~\citeyearpar{yang2026eventvla}$^{*}$ & Yes & 100/24 & 24/1 & 94/6 & 51/1 & 93/30 & 94/48 & 92/64 & 97/48 & 58/4 & 44/5 & 20/2 & 59/1 & 68.83/19.50 & 44.17 \\
$\pi_{0.5}$~\citeyearpar{pi05vision}$^{*}$ & Yes & 99/77 & 93/23 & 72/44 & 45/21 & 65/50 & 31/35 & 92/84 & 99/97 & 30/12 & 98/6 & 17/14 & 98/35 & 69.92/41.50 & 55.71 \\
X-VLA~\citeyearpar{zheng2025x}$^{*}$ & Yes & 99/33 & 87/9 & 3/4 & 56/25 & 62/43 & 100/63 & 83/41 & 100/20 & 77/1.3 & 98/1 & 19/2 & 96/15 & 73.33/21.44 & 47.39 \\
$\pi_{0.5}$ (ref.)~\citeyearpar{pi05vision} & Yes & 96.1/-- & 66.6/-- & 36.1/-- & 9.2/-- & 65.9/-- & 41.4/-- & 84.3/-- & 96.2/-- & 52.6/-- & 96.8/-- & 16.7/-- & 62.0/-- & 60.33/-- & -- \\
Xiaomi Robotics-0~\citeyearpar{cai2026xiaomi}$^{*}$ & Yes & 100/9 & 51/16 & 57/8 & 19/1 & 97/58 & 100/57 & 94/49 & 99/12 & 31/1 & 92/6 & 16/6 & 67/1 & 68.58/18.67 & 43.63 \\
\hline
DP~\citeyearpar{chi2023diffusion} & No & 97/0 & 42/0 & 0/0 & 1/0 & 61/5 & 54/0 & 49/0 & 98/0 & 10/0 & 53/0 & 8/0 & 39/0 & 42.67/0.42 & 21.54 \\
ACT~\citeyearpar{zhao2023learning} & No & 97/23 & 56/3 & 1/0 & 0/0 & 32/4 & 58/3 & 68/1 & 94/25 & 42/0 & 85/0 & 7/0 & 88/0 & 52.33/4.92 & 28.63 \\
DP3~\citeyearpar{ze20243d} & No & 99/3 & 72/8 & 3/0 & 2/0 & 77/14 & 90/0 & 85/\textbf{53} & 98/2 & \textbf{70}/0 & \textbf{100}/3 & 17/1 & \textbf{97}/0 & 67.50/7.00 & 37.25 \\
AHA-WAM~\citeyearpar{cai2026aha}$^{*}$ & No & \textbf{100}/0 & 52/0 & 60/\textbf{1} & 32/\textbf{1} & 98/17 & \textbf{100}/19 & 90/27 & 98/3 & 63/\textbf{1} & 99/3 & 13/0 & 62/0 & 72.25/5.92 & 39.08 \\
FastWAM~\citeyearpar{yuan2026fast}$^{*}$ & No & 99/0 & \textbf{82}/0 & \textbf{81}/0 & \textbf{52}/0 & \textbf{99}/60 & 95/7 & \textbf{94}/0 & \textbf{100}/2 & 66/0 & 98/0 & 14/0 & 91/0 & \textbf{80.92}/5.75 & 43.33 \\
\rowcolor[HTML]{F2F2F2}
Ours & No & \textbf{100}/\textbf{66} & 56/\textbf{17} & 5/0 & 14/\textbf{1} & 87/\textbf{63} & 93/\textbf{29} & 89/\textbf{53} & 98/\textbf{38} & 64/\textbf{1} & \textbf{100}/\textbf{4} & \textbf{34}/\textbf{3} & 91/\textbf{54} & 69.25/\textbf{26.75} & \textbf{48.00} \\
\hline
\end{tabular}}
\vspace{-0.2cm}
\end{table*}

\subsection{LIBERO Results and Ablation Study}

\paragraph{Overall comparison.}
Our MoT policy reaches 96.95\% average success on LIBERO, slightly above $\pi_{0.5}$ at 96.9\% and above UniVLA at 95.2\%. It also exceeds the published Diffusion Policy, DiT Policy, and MDT references by 24.55, 14.55, and 20.85 points, respectively. The complete table spans policies trained from scratch, pretrained VLA models, spatial VLA models, and world-action models. This comparison shows that the vision-first policy achieves the highest aggregate score in the table while using no large-scale robot-action or embodied pretraining.

\begin{table}[t]
\centering
\caption{LIBERO success rates under the standard four-suite evaluation. Ours uses visual pretraining but no large-scale robot-action or embodied pretraining. Best and second-best results are highlighted in bold and underlined.}
\label{tab:comparison_libero}
\scriptsize
\begin{tabular}{lccccc}
\hline
Method & Spatial & Object & Goal & Long & Avg \\
\hline
Diffusion Policy (scratch)~\citeyearpar{kim2025fine} & 78.3 & 92.5 & 68.3 & 50.5 & 72.4 \\
MDT (scratch)~\citeyearpar{kim2025fine} & 78.5 & 87.5 & 73.5 & 64.8 & 76.1 \\
TraceVLA~\citeyearpar{zheng2024tracevla} & 84.6 & 85.2 & 75.1 & 54.1 & 74.8 \\
Octo~\citeyearpar{team2024octo} & 78.9 & 85.7 & 84.6 & 51.1 & 75.1 \\
OpenVLA~\citeyearpar{kim2024openvla} & 84.7 & 88.4 & 79.2 & 53.7 & 76.5 \\
DiT Policy (fine-tuned)~\citeyearpar{kim2025fine} & 84.2 & 96.3 & 85.4 & 63.8 & 82.4 \\
SpatialVLA~\citeyearpar{qu2025spatialvla} & 88.2 & 89.9 & 78.6 & 55.5 & 78.1 \\
UniMimic~\citeyearpar{chen2025unifying} & 89.0 & 91.0 & 85.0 & 59.0 & 81.0 \\
WorldVLA~\citeyearpar{cen2025worldvla} & 87.6 & 96.2 & 83.4 & 60.0 & 81.8 \\
ThinkAct~\citeyearpar{huang2025thinkact} & 88.3 & 91.4 & 87.1 & 70.9 & 84.4 \\
$\pi_0$~\citeyearpar{black2024pi_0} & 90.0 & 86.0 & 95.0 & 73.0 & 86.0 \\
FlowVLA~\citeyearpar{zhong2026flowvla} & 93.2 & 95.0 & 91.6 & 72.6 & 88.1 \\
SmolVLA~\citeyearpar{shukor1844smolvla} & 93.0 & 94.0 & 91.0 & 77.0 & 88.8 \\
PhysGen~\citeyearpar{song2026learning} & 91.0 & \textbf{99.6} & 93.8 & 78.8 & 90.8 \\
GR00T-N1~\citeyearpar{bjorck2025gr00t} & 94.4 & 97.6 & 93.0 & 90.6 & 93.9 \\
UniVLA~\citeyearpar{bu2025univla} & 96.5 & 96.8 & 95.6 & \underline{92.0} & 95.2 \\
$\pi_{0.5}$~\citeyearpar{pi05vision} & \textbf{98.8} & \underline{98.2} & \textbf{98.0} & \underline{92.4} & \underline{96.9} \\
\rowcolor[HTML]{F2F2F2}
Ours (MoT, no action pretraining) & \underline{98.4} & \textbf{99.2} & \underline{96.4} & \textbf{93.8} & \textbf{96.95} \\
\hline
\end{tabular}
\end{table}

\begin{table}[t]
\centering
\caption{Controlled LIBERO ablations. DINO and PE denote the individual visual backbones. ``w/o GTE'' removes language conditioning. The final MoT policy uses pretrained visual checkpoints and LoRA adaptation.}
\label{tab:libero_ablation}
\scriptsize
\begin{tabular}{lccccc}
\hline
Variant & Spatial & Object & Goal & Long & Avg \\
\hline
DINO w/o GTE & 92.2 & 98.8 & 90.4 & 81.6 & 90.75 \\
PE w/o GTE & 94.6 & 97.8 & 92.8 & 85.4 & 92.65 \\
DINO-only & 97.4 & 98.8 & \textbf{96.6} & 78.6 & 92.85 \\
PE-only & 96.4 & 99.2 & \textbf{96.6} & 88.4 & 95.15 \\
MoT, zero-init + LoRA & 6.6 & 12.4 & 6.2 & 0.0 & 6.30 \\
MoT, zero-init + full fine-tuning & 96.6 & 98.2 & 94.4 & 88.6 & 94.45 \\
\rowcolor[HTML]{F2F2F2}
MoT (ours) & \textbf{98.4} & \textbf{99.2} & 96.4 & \textbf{93.8} & \textbf{96.95} \\
\hline
\end{tabular}
\end{table}

\paragraph{Suite-wise performance.}
The MoT policy reaches 98.4\% on LIBERO-Spatial, 99.2\% on LIBERO-Object, 96.4\% on LIBERO-Goal, and 93.8\% on LIBERO-Long. The strongest relative gain appears on LIBERO-Long, where the policy exceeds UniVLA by 1.8 points and $\pi_0$ by 20.8 points. The result is consistent with the intended division of labor: language identifies the target behavior, while the visual workspace preserves the object and layout information needed to execute multi-stage interactions.

\paragraph{Backbone and language ablations.}
Table~\ref{tab:libero_ablation} isolates the contribution of visual backbone choice, language conditioning, and checkpoint initialization. Removing the language encoder from DINO and PE reduces the average to 90.75\% and 92.65\%, showing vision-first does not mean language-free. With language conditioning retained, PE-only reaches 95.15\% and DINO-only reaches 92.85\%, while MoT reaches 96.95\%. The result supports repeated visual interaction, but the margin should be interpreted as an empirical comparison under this implementation rather than as a claim that MoT is a new fusion algorithm.

The initialization ablation is larger than the backbone ablation. A zero-initialized MoT with LoRA reaches only 6.30\%, whereas full fine-tuning from the same zero initialization reaches 94.45\%. The gap indicates that the pretrained visual checkpoints carry information that is difficult to recover from the downstream demonstrations alone. At the same time, the full-fine-tuning zero-initialized model remains below the checkpoint-initialized MoT model by 2.50 points, linking the final performance to the visual foundation representations used by the policy.

\subsection{LIBERO-Plus Robustness}

\paragraph{Aggregate robustness.}
The MoT checkpoint reaches 68.3\% on the complete LIBERO-Plus benchmark without adaptation to the newly generated instances. This is higher than $\pi_0$-FAST at 61.6\%, $\pi_0$ at 53.6\%, UniVLA at 42.9\%, NORA at 39.0\%, WorldVLA at 25.0\%, and OpenVLA at 15.6\%. The Total score is computed over all generated instances, so it is not the arithmetic mean of the seven dimension-wise percentages.

\begin{table*}[t]
\centering
\caption{LIBERO-Plus zero-shot success rates under seven perturbation dimensions. The policies are evaluated directly from LIBERO checkpoints without tuning on LIBERO-Plus. Total is the official aggregate over all generated instances.}
\label{tab:comparison_liberoplus}
\scriptsize
\begin{tabular}{l|ccccccc|c}
\hline
Method & Camera & Robot & Language & Light & Background & Noise & Layout & Total \\
\hline
OpenVLA~\citeyearpar{kim2024openvla} & 0.8 & 3.5 & 23.0 & 8.1 & 34.8 & 15.2 & 28.5 & 15.6 \\
NORA~\citeyearpar{hung2025nora} & 2.2 & 37.0 & 65.1 & 45.7 & 58.6 & 12.8 & 62.1 & 39.0 \\
WorldVLA~\citeyearpar{cen2025worldvla} & 0.1 & 27.9 & 41.6 & 43.7 & 17.1 & 10.9 & 38.0 & 25.0 \\
UniVLA~\citeyearpar{bu2025univla} & 1.8 & \textbf{46.2} & \textbf{69.6} & 69.0 & 81.0 & 21.2 & 31.9 & 42.9 \\
$\pi_0$~\citeyearpar{black2024pi_0} & 13.8 & 6.0 & 58.8 & \underline{85.0} & \underline{81.4} & \textbf{79.0} & \underline{68.9} & 53.6 \\
$\pi_0$-FAST~\citeyearpar{pertsch2025fast} & \underline{65.1} & 21.6 & 61.0 & 73.2 & 73.2 & 74.4 & 68.8 & \underline{61.6} \\
\rowcolor[HTML]{F2F2F2}
Ours (MoT, no action pretraining) & \textbf{66.0} & 45.4 & 53.2 & \textbf{93.9} & \textbf{85.5} & \underline{74.7} & \textbf{74.3} & \textbf{68.3} \\
\hline
\end{tabular}
\end{table*}

\begin{table}[t]
\centering
\caption{Real-robot success rates under matched fine-tuning data. Each condition uses 20 trials. Layout, distractor, and lighting variations are out-of-distribution relative to the training scenes. Task names span all perturbation rows; the average is computed over all 11 task-condition rows.}
\label{tab:real_robot}
\scriptsize
\setlength{\tabcolsep}{4.5pt}
\renewcommand{\arraystretch}{1.15}
\begin{tabular}{@{}llccc@{}}
\toprule
\multirow{2}{*}{Task} & \multirow{2}{*}{Perturbation} & \multicolumn{3}{c}{Success rate (\%)} \\
\cmidrule(lr){3-5}
& & OpenVLA & $\pi_{0.5}$ & \cellcolor[HTML]{F2F2F2}\textbf{Ours} \\
\midrule
\multirow{3}{*}{\shortstack[l]{Vegetable\\to bowl}} & Layout & 60 & 100 & \cellcolor[HTML]{F2F2F2}\textbf{100} \\
& Distractor & 35 & \textbf{90} & \cellcolor[HTML]{F2F2F2}85 \\
& Lighting & 0 & 50 & \cellcolor[HTML]{F2F2F2}\textbf{55} \\
\midrule
\multirow{3}{*}{Stack block} & Layout & 40 & 90 & \cellcolor[HTML]{F2F2F2}\textbf{100} \\
& Distractor & 25 & 90 & \cellcolor[HTML]{F2F2F2}\textbf{90} \\
& Lighting & 0 & 40 & \cellcolor[HTML]{F2F2F2}\textbf{65} \\
\midrule
\multirow{3}{*}{Stack cup} & Layout & 0 & 85 & \cellcolor[HTML]{F2F2F2}\textbf{90} \\
& Distractor & 0 & 75 & \cellcolor[HTML]{F2F2F2}\textbf{90} \\
& Lighting & 0 & 35 & \cellcolor[HTML]{F2F2F2}\textbf{45} \\
\midrule
Wipe whiteboard & Layout & 0 & 20 & \cellcolor[HTML]{F2F2F2}\textbf{35} \\
\midrule
\shortstack[l]{Roller into drawer\\and close} & Layout & 0 & 40 & \cellcolor[HTML]{F2F2F2}\textbf{55} \\
\midrule
\multicolumn{2}{l}{\textbf{Average over all rows}} & 14.55 & 65.00 & \cellcolor[HTML]{F2F2F2}\textbf{73.64} \\
\bottomrule
\end{tabular}
\end{table}

\paragraph{Where the policy is robust.}
The policy leads on camera, lighting, background, and layout perturbations. It reaches 93.9\% under lighting variation and 85.5\% under background variation, exceeding $\pi_0$ by 8.9 and 4.1 points. It reaches 74.3\% under layout changes, 5.4 points above $\pi_0$ and 5.5 points above $\pi_0$-FAST; its 66.0\% camera score is also above the 65.1\% reported for $\pi_0$-FAST. These settings require the policy to re-localize objects and update spatial relations from changed observations~\cite{zhou2026tag,chen2026radar}, which directly tests the visual workspace described in the method.

Robot-state, noise, and language perturbations show a different pattern. Our 45.4\% robot-state score is slightly below UniVLA at 46.2\%, and the 74.7\% noise score remains below $\pi_0$ at 79.0\% while exceeding $\pi_0$-FAST at 74.4\%. Language perturbation is the clearest weakness: our 53.2\% is below NORA at 65.1\% and UniVLA at 69.6\%. This split supports the intended interpretation of the architecture. Visual representations carry much of the robustness to scene and configuration changes, while language remains a main source of error when the instruction itself is perturbed.

\begin{figure*}[t]
    \centering
    \includegraphics[width=0.95\textwidth]{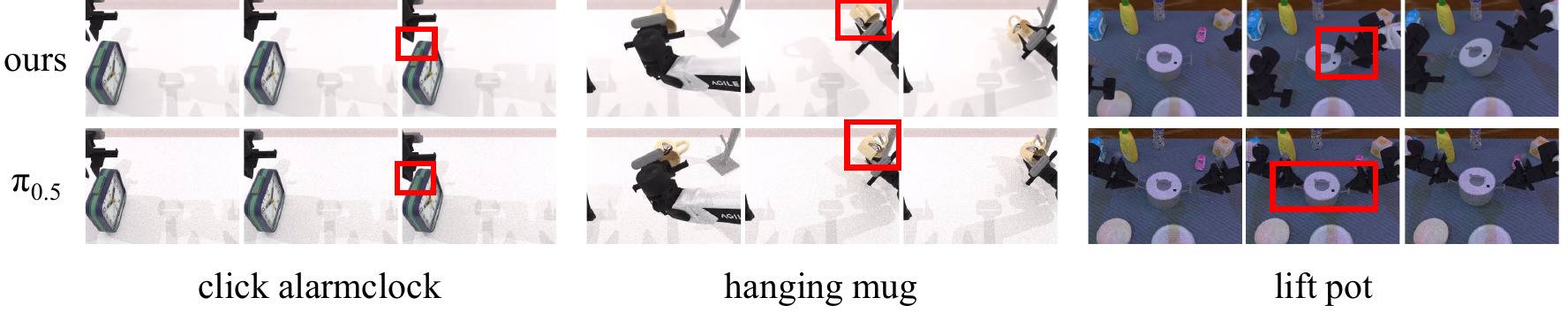}
    \caption{Fine-grained visual grounding separates the successful and failed RoboTwin rollouts. In click alarmclock, $\pi_{0.5}$ misses the click target while our policy localizes it precisely. In hanging mug, $\pi_{0.5}$ does not rotate the mug handle into alignment with the hanging rod while our policy does. In lift pot, $\pi_{0.5}$ misses the two handles while our policy places both grippers on the correct grasp regions.}
    \label{fig:simu_qualitative}
\end{figure*}

\begin{figure}[t]
    \centering
    \includegraphics[width=0.9\columnwidth]{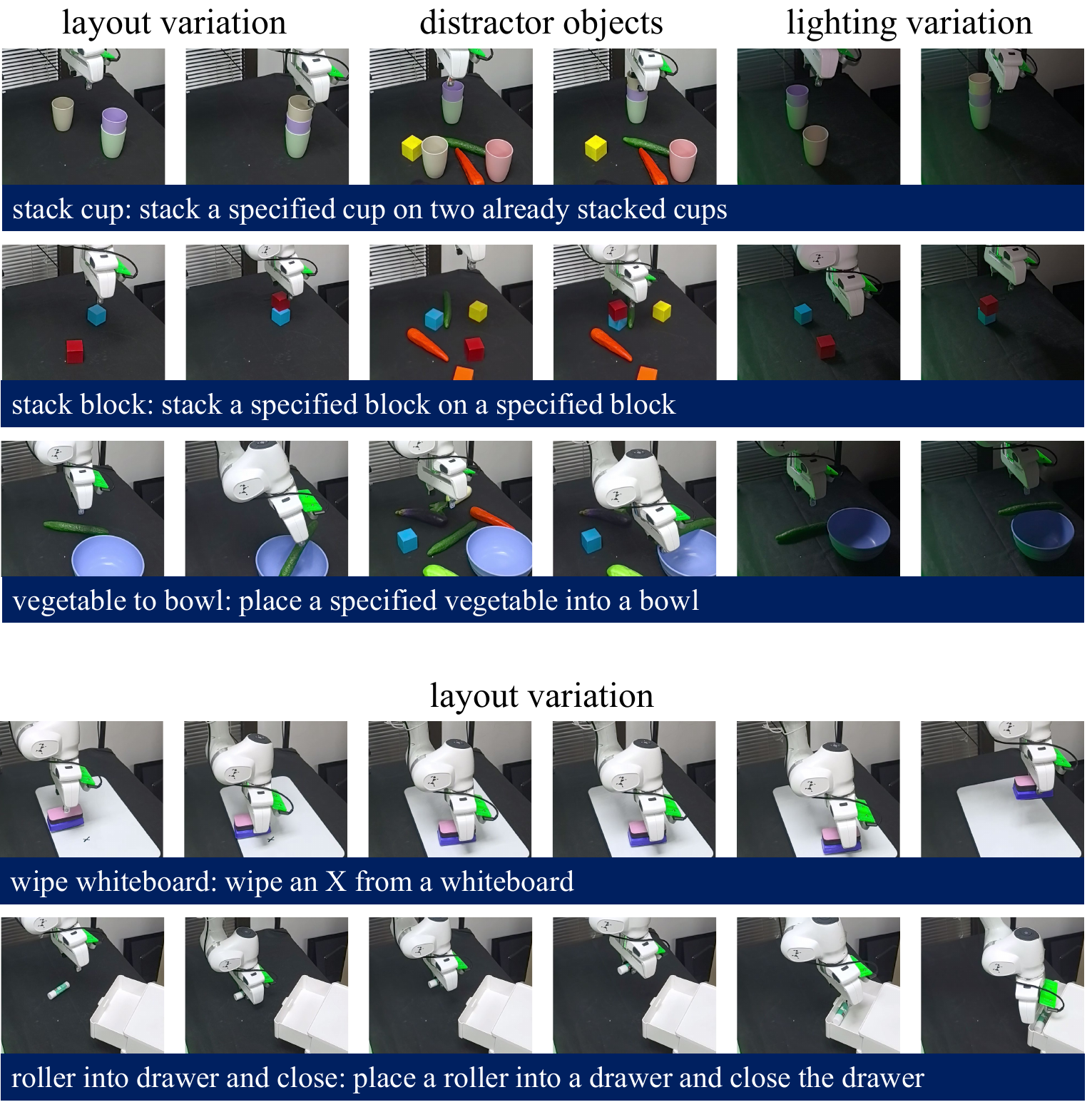}
    \caption{The vision-first policy succeeds across real-robot scene changes. The top block shows the three short-horizon tasks under layout, distractor-object, and lighting variations; the bottom block shows the two long-horizon tasks under layout variation. Each row pairs the changed scene with a representative successful rollout.}
    \label{fig:realworld_qualitative}
\end{figure}

\subsection{Real-Robot Evaluation}

\paragraph{Setup.}
We evaluate a single-arm Franka platform with a fixed camera and a wrist camera. The study contains five tasks: placing a specified vegetable into a specified bowl, stacking a specified block on a specified block, stacking a specified cup on two already stacked cups, wiping an X from a whiteboard, and placing a roller into a drawer followed by fully closing the drawer. The first three are short-horizon tasks and use 50, 79, and 60 demonstrations, respectively; the two long-horizon tasks use 50 and 21 demonstrations. Success is judged manually: the vegetable must be placed in the specified bowl, the block stack must remain stable, the cup must be securely nested, the X must be visibly wiped away, and the roller must remain inside while the drawer is completely closed. We evaluate each task and perturbation condition over 20 trials.

The short-horizon tasks use three out-of-distribution perturbations. Layout variation changes object locations, distractor variation changes object locations and adds distractor objects, and lighting variation changes object locations and illumination. The two long-horizon tasks use layout variation. OpenVLA and $\pi_{0.5}$ are fine-tuned on the same real-robot demonstrations, so the comparison measures the effect of initialization and representation under a matched adaptation budget.

\paragraph{Results.}
Our policy obtains 73.64\% average success across the 11 task-condition rows, compared with 65.00\% for $\pi_{0.5}$ and 14.55\% for OpenVLA. It exceeds $\pi_{0.5}$ on layout variation averaged over all five tasks by 9.0 points, on distractor variation by 3.3 points, and on lighting variation by 13.3 points. The largest per-task gains occur on stacking blocks and the two long-horizon tasks: the policy reaches 100\% on block stacking under layout variation, 35\% on whiteboard wiping, and 55\% on the drawer task, compared with 90\%, 20\%, and 40\% for $\pi_{0.5}$.

The real-robot result extends the simulation evidence in a controlled setting. The policy uses visual pretraining but no robot-action pretraining, and it retains higher average success than the action-pretrained baselines under the tested out-of-distribution changes. The comparison is limited to the five tasks and 20 trials per condition listed above; broader embodiment evaluation is outside the scope of the current study.

\subsection{Qualitative Results and Limitations}

Figure~\ref{fig:realworld_qualitative} visualizes the physical evaluation protocol and representative successful rollouts. The short-horizon rows show that the policy must re-localize the target after changing object locations, adding distractors, or changing illumination. The two long-horizon rows require the same visual grounding to persist across multiple actions, including wiping the marked region and placing the roller before closing the drawer.

Figure~\ref{fig:simu_qualitative} provides three matched RoboTwin cases in which $\pi_{0.5}$ fails and our policy succeeds. The cases expose three forms of visual evidence that must survive conversion from observation to action. Click alarmclock requires localizing a small contact target; the failure of $\pi_{0.5}$ comes from a spatially inaccurate click, whereas our policy reaches the target. Hanging mug requires both object identity and the relative orientation of the handle and rod; our policy preserves that relation and rotates the mug into the hanging configuration. Lift pot requires identifying the two correct handles and coordinating both grippers; our policy places the grippers on those handles while $\pi_{0.5}$ misses them. These examples connect qualitative behavior to the method design: dense correspondence supports contact localization, spatially organized features preserve part relations, and the hierarchical action readout exposes that evidence at the layers that produce the corresponding control chunk.

The qualitative figures complement the aggregate results rather than adding new measurements. The remaining scope limitations are concrete: RoboTwin covers only the first 12 tasks in our single-task study, LIBERO-Plus reports the final MoT policy while the DINO-only and PE-only ablations are reported on LIBERO, and the real-robot study uses one Franka platform, five tasks, and 20 trials per condition.

%% file: section/6-conclusion.tex
\section{Conclusion}

We studied a vision-first language-conditioned policy that uses pretrained visual representations as the workspace for manipulation. DINO-v3 and PE-Spatial provide dense correspondence and spatial structure; language is projected into visual space for task conditioning, and a depth-matched action head converts this representation into continuous action chunks. Visual and task-conditioned tokens interact through repeated MoT stages before action decoding. The policy achieves 96.95\% average success on LIBERO and 68.3\% aggregate success on LIBERO-Plus without large-scale robot-action or embodied pretraining. LIBERO performance is comparable to action-pretrained $\pi_{0.5}$, while LIBERO-Plus leads the baselines and remains strongest under camera, lighting, background, and layout perturbations. Ablations show that language conditioning is necessary, each pretrained stream is effective alone, and combining them with MoT improves performance; zero-initialized variants underperform checkpoint-initialized models, supporting the contribution of pretrained visual structure. On the first 12 RoboTwin tasks with single-task training, the policy obtains 69.25\% clean and 26.75\% randomized success. On a real Franka platform, it reaches 73.64\% average success across reported task-condition rows, versus 65.00\% for $\pi_{0.5}$ and 14.55\% for OpenVLA. These results indicate that a visual policy workspace can support simulated and physical manipulation under tested scene changes, while evidence remains limited to the evaluated task subsets, standard protocols, one real-robot platform, and current trial counts. Qualitative rollout evidence is deferred to the next revision.